\documentclass[letterpaper]{article} 
\usepackage[ccby]{aaai2027}  
\usepackage[hyphens]{url}  
\usepackage{graphicx} 
\usepackage{natbib}  
\usepackage{caption} 
\usepackage{algorithm}
\usepackage{algorithmic}

\usepackage{newfloat}
\usepackage{listings}
\DeclareCaptionStyle{ruled}{labelfont=normalfont,labelsep=colon,strut=off} 
\floatstyle{ruled}
\newfloat{listing}{tb}{lst}{}
\floatname{listing}{Listing}

\usepackage{booktabs}
\usepackage{booktabs}
\usepackage{multirow}
\usepackage{adjustbox}
\usepackage{amsmath}
\usepackage{amssymb}
\usepackage[table]{xcolor}
\usepackage{amsmath}
\usepackage[capitalize,noabbrev]{cleveref}
\usepackage{arydshln}
\usepackage{siunitx}
\usepackage{enumitem}
\definecolor{SoftOrange}{HTML}{FEF3E8}
\definecolor{SoftBlue}{HTML}{EEF4FD}
\definecolor{DarkOrange}{HTML}{D46A2B} 
\definecolor{DarkBlue}{HTML}{1F3AAE}
\definecolor{MyBlue}{HTML}{1F3AAE}
\definecolor{MyPurple}{HTML}{5A2E8A}

\usepackage{tikz} 
\newcommand{\datasetnum}[1]{ \tikz[baseline=(char.base)]{ \node[ shape=circle, fill=black, text=white, minimum size=0.8em,inner sep=0pt, font=\scriptsize\bfseries ] (char) {#1}; }}

\title{Uncertainty and Granularity: How Supervision Shapes Model Calibration}
\author{
    \makebox[0.35\textwidth][c]{Leixin Zhang}%
    \makebox[0.35\textwidth][c]{Çağrı Çöltekin}
}
\affiliations{
    \makebox[0.35\textwidth][c]{\normalsize University of Tübingen}%
    \makebox[0.35\textwidth][c]{\normalsize University of Tübingen}\\
    \makebox[0.35\textwidth][c]{leixin.zhang@uni-tuebingen.de}%
    \makebox[0.35\textwidth][c]{ccoltekin@sfs.uni-tuebingen.de}
}

\begin{document}

\maketitle

\begin{abstract}

Model calibration measures how well model-predicted probabilities align with empirical correctness. Existing work has largely attributed miscalibration (the mismatch between predicted and empirical probabilities) to model architecture, optimization, and training dynamics, while the role of supervision signals has received less attention in calibration research. 
Standard machine learning pipelines typically discard information about multi-annotator uncertainty and label-space granularity, aggregating annotator judgments into a so-called “ground truth” label or collapsing fine-grained ordinal annotations into “yes” or “no” decisions to fit downstream applications. This obscures annotator disagreement, ambiguity, and the distinction between prototypical and borderline cases.
In this study, we investigate how supervision target construction affects calibration along two dimensions: multi-annotator uncertainty and label-space granularity.
Our experiments across six NLP datasets and eight models demonstrate that soft supervision, which captures empirical multi-annotator uncertainty, improves predictive performance and calibration. 
Furthermore, compared to binary soft supervision, full ordinal soft supervision provides additional calibration gains and improves prediction consistency across independent runs.
Reliability diagrams and temperature-scaling analyses reveal that hard supervision produces overly concentrated predictive distributions. Although temperature scaling reduces this sharpness, it does not match the calibration achieved by ordinal soft supervision. 
Ultimately, these findings highlight that supervision representation is a foundational design choice that shapes the calibration of NLP systems, rather than a mere preprocessing step.

\end{abstract}

\section{Introduction}

Model calibration quantifies how well a model's predicted probabilities align with the empirical correctness of its outputs. 
A model is considered well calibrated if a prediction made with $0.8$ confidence has roughly an $80\%$ chance of being correct \cite{guo2017calibration,mukhoti2020calibrating,minderer2021revisiting,wang2023calibration}. 
Calibration is particularly important in real-world applications where predicted probabilities inform downstream decisions. For instance, a prediction may be accepted only when its estimated confidence exceeds a predefined threshold; otherwise, the system may abstain from producing an output. Poorly calibrated models can assign unwarranted certainty to incorrect outputs or underestimate the reliability of correct ones, making it difficult to reliably assess uncertainty and trust model predictions.
A body of research has shown that modern deep learning models are often miscalibrated, and prior work has identified several factors contributing to this phenomenon, including optimization with certain objective functions \cite{mukhoti2020calibrating}, architectural choices such as model depth and width \cite{minderer2021revisiting}, training procedures such as batch normalization, weight decay, and training duration \cite{guo2017calibration}, and distribution shift of datasets \cite{ovadia2019can}.

\begin{figure*}
    \centering
    \includegraphics[width=1\linewidth]{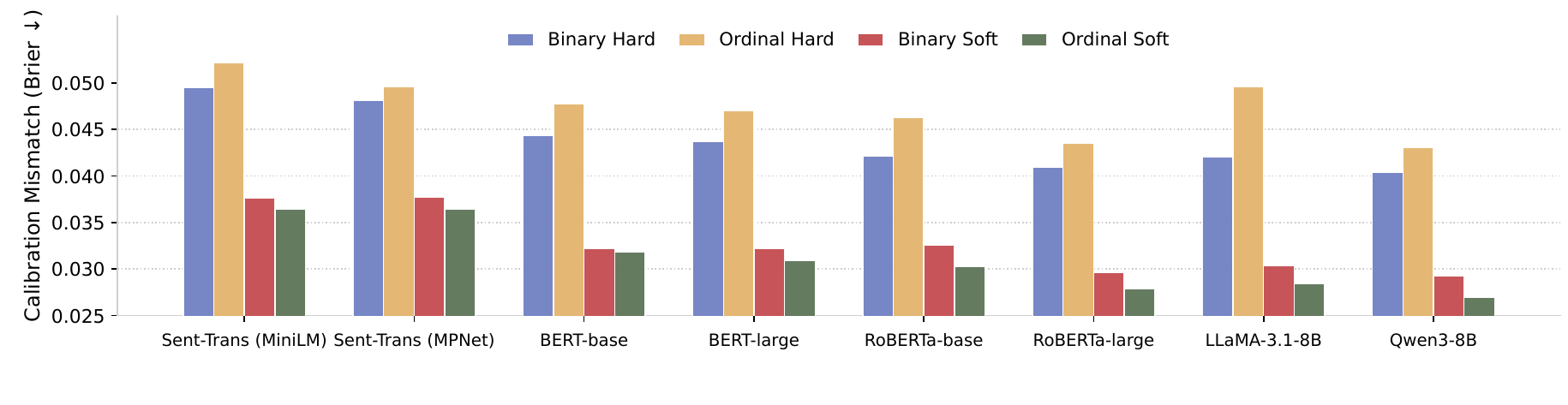}
    \caption{Calibration mismatch on Wikipedia Talk. Brier scores are computed on the corresponding binary task for all methods; predictions from ordinal models are mapped to binary probabilities to enable direct comparison. (The $y$-axis begins at 0.025 to better illustrate the differences.)}    \label{fig:wikipedia_brier}
\end{figure*}


We argue that model miscalibration can also originate from the supervision signal itself in supervised training.  
Specifically, we hypothesize that how a supervision target represents multi-annotator uncertainty and label-space granularity directly shapes calibration.
Modern supervised learning typically assumes a single ground-truth label for each instance during both training and evaluation. Within this paradigm, labels that deviate from the majority annotation are often treated as annotation noise or indicators of poor data quality. This paradigm implicitly assumes that category boundaries are always well-defined and that every instance admits a unique correct label. 
However, semantic ambiguity and uncertainty are pervasive in human concepts and language use \cite{plank-2022-problem,jiang-marneffe-2022-investigating,zhang2026disagreement}. As noted by \citet{wiebe2005annotating}, human-annotated items often include both clear examples and borderline cases that are inherently difficult to resolve even in seemingly straightforward classification tasks, such as distinguishing a “dog” from a “wolf” in animal recognition or resolving organization versus location in named entity recognition. 
More generally, category membership often exhibits a graded structure rather than sharp boundaries, so non-prototypical instances do not fit neatly into discrete categories and instead elicit varied judgments along a continuum \cite{rosch1973internal,rosch1973natural}.
Such variation is especially pronounced in subjective tasks like hate speech detection, where human interpretations are shaped by cultural background, personal experience, and context \cite{zhang2026modeling,huang2023culturally,sang2022origin}. In these settings, disagreement may reflect genuine interpretive diversity rather than merely annotation error, and meaningful signals are lost when uncertainty and granularity are discarded \cite{kennedy2020constructing}.
While human disagreement in binary and categorical classification has received growing attention, uncertainty in fine-grained ordinal judgments, such as Likert-scale annotations, remains comparatively underexplored.
In practice, multi-annotator Likert-scale ratings are commonly aggregated via simple averaging or majority voting to produce a single scalar supervision target, or collapsed into binary yes/no labels to fit downstream applications \cite{ovesdotter-alm-2011-subjective,zhang2025proposal}.
Although convenient, these practices systematically strip away the uncertainty and structural nuance inherent in human judgments.

In this study, we systematically examine how the structure of supervision targets affects model calibration along two orthogonal axes: multi-annotator uncertainty and label-space granularity. Evaluating eight models across six multi-annotator NLP datasets, we show that collapsing human variation into hard targets induces systematic overconfidence, whereas distributional supervision improves model predictive performance and calibration.
We further demonstrate that full ordinal soft supervision improves calibration and stability compared to binary soft supervision.

\section{Background}

\paragraph{Model Calibration Evaluation.}
Common calibration assessments include reliability diagrams, Expected
Calibration Error (ECE), and the Brier score. Reliability diagrams partition
predictions into confidence bins and compare the mean confidence
$\operatorname{conf}(B_m)$ with the empirical accuracy
$\operatorname{acc}(B_m)$ in each bin. ECE summarizes these discrepancies as:
\begin{equation}
\operatorname{ECE}
=
\sum_{m=1}^{M}
\frac{|B_m|}{N}
\left|
\operatorname{acc}(B_m)
-
\operatorname{conf}(B_m)
\right|,
\end{equation}
where $B_m$ denotes the set of predictions in bin $m$. Because ECE depends on
the binning scheme and typically evaluates correctness against a single
ground-truth label, it is less suitable when the target itself represents
human annotation uncertainty \cite{baan-etal-2022-stop}. The Brier score directly compares
complete probability distributions and naturally accommodates soft targets
derived from annotator label distributions. 
\begin{equation}
\operatorname{Brier}
=
\frac{1}{N}
\sum_{i=1}^{N}
\sum_{k=1}^{K}
\left(p_{ik}-q_{ik}\right)^2,
\end{equation}
where $p_{ik}$ and $q_{ik}$ denote the predicted and empirical target
probabilities for class $k$. In this study, we primarily use the Brier score as our calibration metric.


\paragraph{Factors Contributing to Model Miscalibration.}
Prior work attributes model miscalibration to several aspects of model training and deployment. At the optimization level, objectives such as cross-entropy and negative log-likelihood encourage models to concentrate probability mass on the observed target label, which can promote overconfident predictions \cite{mukhoti2020calibrating}. Architectural and training choices also affect calibration, including model size, batch normalization, weight decay, and training duration \cite{guo2017calibration,minderer2021revisiting}. Calibration may further deteriorate under distribution shift, as confidence estimates learned in-distribution often transfer poorly to out-of-distribution data \cite{ovadia2019can}. 





\paragraph{Model Calibration Methods.} Prior work has introduced a range of post-hoc methods for improving probabilistic calibration. Platt scaling fits a sigmoid transformation to model scores \cite{platt1999probabilistic}. Isotonic regression learns a non-parametric monotonic mapping without imposing a fixed functional form \cite{zadrozny2002transforming}. Temperature scaling has become one of the most widely used approaches for deep neural networks: it rescales logits using a single parameter and is simple to apply \cite{guo2017calibration}. Subsequent work has proposed adaptive temperature-scaling methods \cite{uma2022scaling,balanya2024adaptive}, batch-level calibration procedures \cite{zhou2024batch}, and lightweight correction modules that refine uncertainty estimates produced by a base model \cite{li-etal-2025-towards}. 

\paragraph{Research Gap: Uncertainty and Ordinal Granularity.} Recent work has also examined calibration under human disagreement and subjective annotation \cite{baan-etal-2022-stop}. Nevertheless, most existing approaches treat annotation as binary or categorical. The ordinal structure of Likert-scale annotations remains underexplored. We investigate how annotation uncertainty, ordinal structure, and their interaction affect model calibration.

\section{Supervision Representation Framework}
\label{sec:framework}

We study how supervision representations affect model calibration by varying target constructions along two axes: multi-annotator uncertainty and label-space granularity. We ground our analysis in NLP datasets containing multiple annotations per item collected on ordinal scales. Consider a dataset with an ordered label space \(\mathcal{Y}=\{0,\ldots,K-1\}\) where item \(i\) is annotated by \(A_{i}\) annotators. We compute the empirical probability of each ordinal class \({k\in }\mathcal{Y}\) as:
\begin{equation}{p}_{{i,k}}=\frac{1}{A_{i}}\sum _{a=1}^{A_{i}}\mathbb{I}\!\left[{y}_{{i,a}}=k\right],\end{equation}
where \(\mathbb{I}[\cdot]\) denotes the indicator function and \({y}_{{i,a}}\) is the label assigned by the \({a}\)-th annotator. The empirical annotation distribution for item \(i\) is thus:
\begin{equation} \mathbf{y}_i = \big({p_{i,0}}, \dots, {p_{i,K-1}}\big). \label{full_dist_eq} \end{equation}

\subsection{Two Axes of Supervision Construction} \label{sec:two-axes}
The \emph{uncertainty axis} distinguishes a distributional target from a point-estimate (aggregated) target, while the \emph{granularity axis} distinguishes the original \(K\)-class ordinal space from binarized decisions. We instantiate their \({2\times 2}\) factorial combination as follows.\\

\noindent \textit{Ordinal Soft (OS)} is the complete empirical distribution \(\mathbf{y}_i^{\mathrm{OS}} = \mathbf{y}_i\) (\cref{full_dist_eq}),
which retains both annotator variation and the full ordinal label space.
\textit{Ordinal Hard (OH)} aggregates multiple annotations into a single label, typically via the mean, median, or mode of the Likert responses. In this study, we define the Ordinal Hard target \({y}_{{i}}^{\mathrm{OH}}\) by rounding the mean annotation score to the nearest ordinal category:
\begin{equation}{y}_{{i}}^{\mathrm{OH}}{=}\mathrm{round}\!\left(\frac{{1}}{{A}_{{i}}}\sum _{{a=1}}^{{A}_{{i}}}{y}_{{i,a}}\right){.}\end{equation}

\noindent \textit{Binary Soft (BS).}
Many downstream applications require a binary decision, such as whether a comment should be flagged as toxic and prevented from further dissemination.
We partition the ordinal scale at its midpoint into positive and negative probability mass, defining the positive mass as:

\begin{equation}
p_i^{+}
=
\sum_{k \geq \left\lfloor K/2 \right\rfloor} p_{i}(k).
\label{eq:positive-mass}
\end{equation}
Here, $\lfloor \cdot \rfloor$ denotes the floor function, which rounds down
to the nearest integer.\footnote{For example, when $K=7$ and
$\mathcal{Y}=\{0,\ldots,6\}$, the threshold is 3; therefore, categories
$3,4,5,$ and $6$ are included in the positive side of the binary partition.}
The scalar $p_i^{+}$ represents the empirical probability of the positive class. The binary soft representation is as in \cref{bs_eq}. This representation preserves multi-annotator uncertainty at the cost of reduced label-space granularity compared to ordinal labels.

\begin{equation}
\mathbf{y}^{\mathrm{BS}}_i=(1-p_i^+,p_i^+).
\label{bs_eq}
\end{equation}

\noindent \textit{Binary Hard (BH).}
To obtain a discrete binary decision, we threshold the positive probability mass $p_i^+$ at $0.5$. This produces the conventional majority-voted binary label, discarding both annotator uncertainty and ordinal granularity.
\begin{equation}
y_i^{\mathrm{BH}} = \mathbb{I}[p_i^+ \geq 0.5].
\end{equation}
\\

\subsection{Learning Objectives}
\label{sec:objectives}

Let \(f_\theta(x_i)\) denote a classification model parameterized by \({\theta }\), which outputs a single scalar logit for binary targets and a \({K}\)-dimensional logit vector for ordinal targets. Across a training set of \({N}\) instances, we optimize the model using binary cross-entropy for binary targets and cumulative ordinal cross-entropy for ordinal targets.\\

\noindent \textit{Binary Cross-Entropy.}
For a binary target $y \in [0, 1]$, the model predicts $\hat{p}^+ = \sigma(f_\theta(x))$, where $\sigma(\cdot)$ denotes the sigmoid function, and minimizes:
\begin{equation}
\mathcal{L}_{\mathrm{BCE}} = \mathbb{E} \Big[ -y \log \hat{p}^+ - (1 - y) \log (1 - \hat{p}^+) \Big].
\label{eq:bce}
\end{equation}
Here, Binary Hard sets $y = y^{\mathrm{BH}}$, whereas Binary Soft sets $y = p^+$.\\

\noindent \textit{Cumulative Ordinal Cross-Entropy.}
Standard cross-entropy and Kullback-Leibler divergence \cite{kullback1951information} do not explicitly encode distances between label categories and therefore do not inherently distinguish adjacent-category errors from errors spanning multiple ordinal levels. To capture the ordinal structure of Likert-scale supervision, we adopt a cumulative ordinal cross-entropy objective that operates on cumulative probabilities \cite{frank2001simple}. Specifically, a $K$-level ordinal task is decomposed into $K-1$ binary decisions. The total loss is computed as the sum of the binary losses across all $K-1$ thresholds.
The ground-truth cumulative mass at threshold $k$ is:
\begin{equation}
c_k = \sum_{j=k}^{K-1} p_j,
\quad k = 1, \ldots, K-1,
\end{equation}
where $p_j$ denotes the empirical probability for Ordinal Soft and the one-hot target $\mathbb{I}[y^{\mathrm{OH}} = j]$ for Ordinal Hard. For ordinal models, the predicted class probabilities are given by $\hat{\mathbf{p}} = (\hat{p}_0, \ldots, \hat{p}_{K-1}) = \operatorname{softmax}(f_\theta(x))$, with the predicted cumulative mass:
\begin{equation}
\hat{c}_k = \sum_{j=k}^{K-1} \hat{p}_j,
\quad k = 1, \ldots, K-1.
\end{equation}

\noindent We minimize the expected cumulative cross-entropy summed across all $K-1$ thresholds:
\begin{equation}
\mathcal{L}_{\mathrm{CumCE}} = \mathbb{E}\left[ - \sum_{k=1}^{K-1} \Big( c_k \log \hat{c}_k + (1 - c_k) \log (1 - \hat{c}_k) \Big) \right].
\label{eq:cumce}
\end{equation}

\begin{table}[t]
\centering
\small
\setlength{\tabcolsep}{3.pt}
\renewcommand{\arraystretch}{1.2}
\begin{tabular}{lcrrrr}
\toprule
Dataset & Classes & \multicolumn{3}{c}{Unique Items} & Annot. \\
\cmidrule(lr){3-5}
 & & Train & Val & Test & \\
\midrule
Sentiment & 3 & 56,980 & 18,993 & 18,994 & $\sim$5 \\
Offensive & 3 & 21,486 & 7,162 & 7,163 & $\sim$4 \\
HateSpeech & 3 & 3,594 & 1,198 & 1,198 & $\sim$11 \\
Toxic & 5 & 63,621 & 21,207 & 21,207 & $\sim$5 \\
Sentence Similarity & 6 & 4,734 & 1,578 & 1,578 & $\sim$5 \\
Wikipedia Talk & 7 & 13,789 & 4,596 & 4,597 & $\sim$12 \\
\bottomrule
\end{tabular}
\caption{Summary statistics of the multi-annotator datasets after preprocessing, including the number of ordinal classes, unique items per split (Train, Val, Test), and the average number of annotations per item (\text{Annot.}). All splits are partitioned at the item level to prevent data leakage.
}
\label{tab:datasets}
\end{table}

\section{Experimental Design}
\label{sec:experiments}
Our empirical evaluation centers on the core questions: how multi-annotator uncertainty and label-space granularity shape model calibration, and whether these effects hold consistently across datasets, model families, and model scales. In this section, we introduce six multi-annotator datasets, eight models and training configurations used in our experiments.

\subsection{Datasets}

We evaluate on six multi-annotator NLP datasets spanning diverse NLP tasks. Their ordinal scales range from three to seven categories. \cref{tab:datasets} reports dataset statistics.
\datasetnum{1} The \textit{Sentiment} dataset: DynaSent \cite{potts-etal-2021-dynasent}, which originally contains 121,634 sentences labeled as \textit{negative}, \textit{neutral}, \textit{positive}, or \textit{mixed}. To obtain a strictly ordinal label space, we exclude items whose majority label is \textit{mixed} and discard minority \textit{mixed} annotations from the remaining items. This leaves 94,967 sentences with labels mapped to ${0,1,2}$. \datasetnum{2} The \textit{Offensive Language} dataset \cite{sap-etal-2020-social} uses the labels \textit{no}, \textit{maybe}, and \textit{yes}. After excluding items with fewer than three annotations per item, it contains approximately 128.6k annotations across 35.8k unique items. \datasetnum{3} The \textit{Hate Speech} dataset \cite{kennedy2020constructing} provides graded hatefulness judgments on a three-point scale. Retaining items with at least four annotations leaves approximately 67k annotations across 5,990 items. \datasetnum{4} The \textit{Toxicity} dataset \cite{kumar2021designing} uses a five-point scale ranging from \textit{not toxic} to \textit{extremely toxic}. \datasetnum{5} The \textit{Sentence Similarity} dataset \cite{benito-santos-ghajari-2025-beyond} contains 7,890 sentence pairs, each rated by five annotators on a six-point semantic-equivalence scale. \datasetnum{6} \textit{Wikipedia Talk} \cite{wulczyn2016wikipedia} contains annotations on a seven-point scale ranging from very friendly to very aggressive. Because more than 80\% of its instances belong to the neutral category, we randomly subsample this category, yielding a more balanced subset of approximately 23k items with about 12 annotations per item.

\begin{table*}[t!]
\centering
\small
\setlength{\tabcolsep}{3.5pt}
\renewcommand{\arraystretch}{1.11}
\begin{tabular}{l*{4}{c}@{\hspace{13pt}}*{8}{c}}
\toprule
& \multicolumn{4}{c}{\textbf{Average across Eight Models}} & \multicolumn{8}{c}{\textbf{Model-Specific Brier}$\downarrow$} \\
\cmidrule(lr){2-5}\cmidrule(lr){6-13}
 & Brier$\downarrow$ & F1$\uparrow$ & AUC$\uparrow$ & Corr-Mean$\uparrow$ & {\small \shortstack{Mini\\LM}} & {\small \shortstack{MP\\Net}} & {\small \shortstack{BERT\\Base}} & {\small \shortstack{BERT\\Large}} & {\small \shortstack{RoB.\\Base}} & {\small \shortstack{RoB.\\Large}} & {\small \shortstack{Llama\\3.1 8B}} & {\small \shortstack{Qwen3\\8B}} \\
\midrule
\rowcolor{gray!7}
\multicolumn{13}{l}{\textbf{Sentiment}} \\
\textbf{BH} & 0.059{\scriptsize\,$\pm$\,0.0055} & 0.921{\scriptsize\,$\pm$\,0.0057} & 0.870{\scriptsize\,$\pm$\,0.0288} & 0.477{\scriptsize\,$\pm$\,0.0565} & 0.0684 & 0.0601 & 0.0633 & 0.0613 & 0.0579 & 0.0551 & 0.0512 & 0.0544 \\
\textbf{BS} & 0.055{\scriptsize\,$\pm$\,0.0064} & \textbf{0.922}{\scriptsize\,$\pm$\,0.0065} & 0.874{\scriptsize\,$\pm$\,0.0287} & 0.500{\scriptsize\,$\pm$\,0.0563} & 0.0653 & 0.0559 & 0.0601 & \textbf{0.0571} & 0.0540 & 0.0503 & \textbf{0.0452} & 0.0491 \\
\addlinespace[1pt]
\textbf{OH} & 0.058{\scriptsize\,$\pm$\,0.0060} & 0.917{\scriptsize\,$\pm$\,0.0067} & 0.873{\scriptsize\,$\pm$\,0.0285} & 0.491{\scriptsize\,$\pm$\,0.0587} & 0.0685 & 0.0599 & 0.0628 & 0.0612 & 0.0586 & 0.0544 & 0.0501 & 0.0524 \\
\textbf{OS} & \textbf{0.054}{\scriptsize\,$\pm$\,0.0064} & \textbf{0.922}{\scriptsize\,$\pm$\,0.0061} & \textbf{0.876}{\scriptsize\,$\pm$\,0.0286} & \textbf{0.508}{\scriptsize\,$\pm$\,0.0595} & \textbf{0.0649} & \textbf{0.0557} & \textbf{0.0598} & \textbf{0.0571} & \textbf{0.0537} & \textbf{0.0496} & \textbf{0.0452} & \textbf{0.0486} \\
\midrule
\rowcolor{gray!7}
\multicolumn{13}{l}{\textbf{Offensive}} \\
\textbf{BH} & 0.082{\scriptsize\,$\pm$\,0.0047} & 0.809{\scriptsize\,$\pm$\,0.0112} & 0.900{\scriptsize\,$\pm$\,0.0087} & 0.760{\scriptsize\,$\pm$\,0.0157} & 0.0884 & 0.0804 & 0.0873 & 0.0856 & 0.0836 & 0.0795 & 0.0762 & 0.0764 \\
\textbf{BS} & 0.079{\scriptsize\,$\pm$\,0.0051} & 0.813{\scriptsize\,$\pm$\,0.0111} & 0.903{\scriptsize\,$\pm$\,0.0092} & 0.769{\scriptsize\,$\pm$\,0.0170} & 0.0857 & 0.0777 & 0.0841 & 0.0827 & 0.0806 & 0.0759 & \textbf{0.0717} & 0.0733 \\
\addlinespace[1pt]
\textbf{OH} & 0.086{\scriptsize\,$\pm$\,0.0047} & 0.794{\scriptsize\,$\pm$\,0.0113} & 0.901{\scriptsize\,$\pm$\,0.0090} & 0.765{\scriptsize\,$\pm$\,0.0165} & 0.0918 & 0.0866 & 0.0894 & 0.0902 & 0.0857 & 0.0822 & 0.0792 & 0.0806 \\
\textbf{OS} & \textbf{0.078}{\scriptsize\,$\pm$\,0.0050} & \textbf{0.815}{\scriptsize\,$\pm$\,0.0111} & \textbf{0.904}{\scriptsize\,$\pm$\,0.0088} & \textbf{0.772}{\scriptsize\,$\pm$\,0.0164} & \textbf{0.0846} & \textbf{0.0774} & \textbf{0.0837} & \textbf{0.0820} & \textbf{0.0789} & \textbf{0.0756} & 0.0719 & \textbf{0.0720} \\
\midrule
\rowcolor{gray!7}
\multicolumn{13}{l}{\textbf{Hate Speech}} \\
\textbf{BH} & 0.067{\scriptsize\,$\pm$\,0.0013} & \textbf{0.729}{\scriptsize\,$\pm$\,0.0134} & 0.883{\scriptsize\,$\pm$\,0.0055} & 0.741{\scriptsize\,$\pm$\,0.0100} & 0.0672 & 0.0659 & 0.0681 & 0.0686 & 0.0655 & 0.0661 & 0.0675 & 0.0650 \\
\textbf{BS} & 0.059{\scriptsize\,$\pm$\,0.0021} & 0.689{\scriptsize\,$\pm$\,0.0174} & 0.887{\scriptsize\,$\pm$\,0.0054} & 0.758{\scriptsize\,$\pm$\,0.0109} & 0.0609 & 0.0583 & 0.0610 & 0.0614 & 0.0586 & 0.0568 & 0.0577 & 0.0558 \\
\addlinespace[1pt]
\textbf{OH} & 0.070{\scriptsize\,$\pm$\,0.0039} & 0.643{\scriptsize\,$\pm$\,0.0237} & 0.883{\scriptsize\,$\pm$\,0.0084} & 0.746{\scriptsize\,$\pm$\,0.0162} & 0.0735 & 0.0726 & 0.0766 & 0.0719 & 0.0684 & 0.0645 & 0.0672 & 0.0688 \\
\textbf{OS} & \textbf{0.057}{\scriptsize\,$\pm$\,0.0030} & 0.704{\scriptsize\,$\pm$\,0.0177} & \textbf{0.891}{\scriptsize\,$\pm$\,0.0080} & \textbf{0.766}{\scriptsize\,$\pm$\,0.0152} & \textbf{0.0603} & \textbf{0.0577} & \textbf{0.0599} & \textbf{0.0602} & \textbf{0.0573} & \textbf{0.0540} & \textbf{0.0546} & \textbf{0.0528} \\
\midrule
\rowcolor{gray!7}
\multicolumn{13}{l}{\textbf{Toxic}} \\
\textbf{BH} & 0.060{\scriptsize\,$\pm$\,0.0012} & 0.524{\scriptsize\,$\pm$\,0.0174} & 0.801{\scriptsize\,$\pm$\,0.0136} & 0.588{\scriptsize\,$\pm$\,0.0238} & 0.0617 & 0.0606 & 0.0609 & 0.0596 & 0.0606 & 0.0587 & 0.0590 & 0.0585 \\
\textbf{BS} & 0.051{\scriptsize\,$\pm$\,0.0020} & 0.546{\scriptsize\,$\pm$\,0.0161} & 0.806{\scriptsize\,$\pm$\,0.0133} & 0.606{\scriptsize\,$\pm$\,0.0248} & 0.0536 & 0.0516 & 0.0525 & 0.0521 & 0.0518 & 0.0493 & 0.0481 & 0.0486 \\
\addlinespace[1pt]
\textbf{OH} & 0.072{\scriptsize\,$\pm$\,0.0013} & 0.435{\scriptsize\,$\pm$\,0.0233} & 0.802{\scriptsize\,$\pm$\,0.0140} & 0.586{\scriptsize\,$\pm$\,0.0238} & 0.0742 & 0.0721 & 0.0721 & 0.0714 & 0.0712 & 0.0718 & 0.0725 & 0.0694 \\
\textbf{OS} & \textbf{0.050}{\scriptsize\,$\pm$\,0.0021} & \textbf{0.548}{\scriptsize\,$\pm$\,0.0169} & \textbf{0.809}{\scriptsize\,$\pm$\,0.0141} & \textbf{0.613}{\scriptsize\,$\pm$\,0.0261} & \textbf{0.0531} & \textbf{0.0514} & \textbf{0.0523} & \textbf{0.0518} & \textbf{0.0512} & \textbf{0.0486} & \textbf{0.0479} & \textbf{0.0476} \\
\midrule
\rowcolor{gray!7}
\multicolumn{13}{l}{\textbf{Sentence Similarity}} \\
\textbf{BH} & 0.100{\scriptsize\,$\pm$\,0.0010} & 0.737{\scriptsize\,$\pm$\,0.0074} & 0.857{\scriptsize\,$\pm$\,0.0032} & 0.693{\scriptsize\,$\pm$\,0.0038} & 0.0984 & 0.0997 & 0.1009 & 0.1006 & 0.0982 & 0.1005 & 0.1000 & 0.1000 \\
\textbf{BS} & \textbf{0.094}{\scriptsize\,$\pm$\,0.0066} & \textbf{0.750}{\scriptsize\,$\pm$\,0.0143} & \textbf{0.868}{\scriptsize\,$\pm$\,0.0152} & 0.717{\scriptsize\,$\pm$\,0.0240} & 0.0811 & 0.0859 & \textbf{0.0970} & \textbf{0.0974} & \textbf{0.0957} & \textbf{0.0972} & 0.0977 & \textbf{0.0989} \\
\addlinespace[1pt]
\textbf{OH} & 0.100{\scriptsize\,$\pm$\,0.0033} & 0.722{\scriptsize\,$\pm$\,0.0089} & 0.860{\scriptsize\,$\pm$\,0.0087} & 0.702{\scriptsize\,$\pm$\,0.0109} & 0.0921 & 0.0989 & 0.1019 & 0.1025 & 0.0999 & 0.1010 & 0.1006 & 0.1015 \\
\textbf{OS} & \textbf{0.094}{\scriptsize\,$\pm$\,0.0086} & 0.744{\scriptsize\,$\pm$\,0.0201} & \textbf{0.868}{\scriptsize\,$\pm$\,0.0188} & \textbf{0.722}{\scriptsize\,$\pm$\,0.0305} & \textbf{0.0782} & \textbf{0.0818} & 0.0983 & 0.0977 & 0.0971 & 0.0999 & \textbf{0.0961} & 0.1000 \\
\midrule
\rowcolor{gray!7}
\multicolumn{13}{l}{\textbf{Wikipedia Talk}} \\
\textbf{BH} & 0.044{\scriptsize\,$\pm$\,0.0033} & 0.853{\scriptsize\,$\pm$\,0.0103} & 0.951{\scriptsize\,$\pm$\,0.0062} & 0.831{\scriptsize\,$\pm$\,0.0107} & 0.0495 & 0.0481 & 0.0443 & 0.0437 & 0.0421 & 0.0409 & 0.0421 & 0.0404 \\
\textbf{BS} & 0.033{\scriptsize\,$\pm$\,0.0033} & 0.858{\scriptsize\,$\pm$\,0.0099} & 0.953{\scriptsize\,$\pm$\,0.0058} & 0.857{\scriptsize\,$\pm$\,0.0099} & 0.0377 & 0.0378 & 0.0322 & 0.0322 & 0.0326 & 0.0297 & 0.0304 & 0.0293 \\
\addlinespace[1pt]
\textbf{OH} & 0.047{\scriptsize\,$\pm$\,0.0031} & 0.846{\scriptsize\,$\pm$\,0.0105} & 0.954{\scriptsize\,$\pm$\,0.0065} & 0.824{\scriptsize\,$\pm$\,0.0088} & 0.0521 & 0.0496 & 0.0477 & 0.0471 & 0.0463 & 0.0435 & 0.0496 & 0.0431 \\
\textbf{OS} & \textbf{0.031}{\scriptsize\,$\pm$\,0.0036} & \textbf{0.861}{\scriptsize\,$\pm$\,0.0109} & \textbf{0.956}{\scriptsize\,$\pm$\,0.0064} & \textbf{0.864}{\scriptsize\,$\pm$\,0.0099} & \textbf{0.0364} & \textbf{0.0365} & \textbf{0.0318} & \textbf{0.0309} & \textbf{0.0303} & \textbf{0.0279} & \textbf{0.0284} & \textbf{0.0270} \\
\bottomrule
\end{tabular}
\caption{Overall model-averaged performance (left block, mean and standard deviation across all models and all repeated runs) and model-specific Brier score (right block). \textbf{BH}, \textbf{BS}, \textbf{OH}, and \textbf{OS} denote Binary Hard, Binary Soft, Ordinal Hard, and Ordinal Soft, respectively. All classification metrics are computed on the unified binary task.}
\label{tab:ce_metrics_all_models}
\end{table*}

\subsection{Models}

We evaluate target representations across three model families and multiple
model scales.
\begin{itemize}

    \item \textbf{Sentence transformers:}
    \texttt{all-MiniLM-L6-v2} and \texttt{all-mpnet-base-v2}
    \cite{reimers-2019-sentence-bert}, which produce fixed-dimensional
    sentence embeddings through pooling and contrastive pretraining.

    \item \textbf{Encoder models:}
    \texttt{BERT-base}, \texttt{BERT-large} \cite{devlin2019bert}, \texttt{RoBERTa-base}, and
    \texttt{RoBERTa-large} \cite{zhuang-etal-2021-robustly}.

    \item \textbf{Decoder models:}
    \texttt{Llama-3.1-8B} \cite{grattafiori2024llama} and \texttt{Qwen3-8B} \cite{yang2025qwen3}, included to examine whether the observed
    effects extend to larger autoregressive language models.
         
\end{itemize}

\noindent To isolate the effect of supervision format, we freeze all pretrained model parameters and use MLP probes for classification. For encoder and decoder models, the final-layer hidden states are mean-pooled and passed to a two-layer MLP probe. Only the output dimensionality and loss function are adapted to match the corresponding target format.\footnote{For decoder models, we also evaluated final-token representations to reflect their causal attention architecture, but they consistently underperformed mean pooling. We further compared linear and MLP probing and report only the MLP results, which performed better across settings.} This controlled setup keeps both the pretrained backbone and probing capacity fixed, allowing observed differences to be attributed primarily to the supervision format rather than to model adaptation or model complexity. We use five sets of training, validation, and test seeds, with each configuration repeated twice, resulting in ten runs per model. 

\section{Results and Discussion}

Our results show that soft representations of the full ordinal label space, which preserve both multi-annotator uncertainty and ordinal structure, outperform other supervision formats in both calibration and predictive accuracy. \Cref{tab:ce_metrics_all_models} reports the aggregated performance across models as well as model-specific Brier scores.

\subsection{Effect of Ordinal Granularity }
Comparing binary and ordinal supervision formats directly is challenging due to their differing output spaces. To ensure a fair comparison, we evaluate both on a unified binary decision task by collapsing ordinal predictions at the same midpoint threshold used during target construction. Additionally, we assess continuous alignment via the Pearson correlation with annotation mean, using the expected label value for ordinal models and the positive-class probability ($\hat{p}^+$) for binary models.

As shown in \Cref{tab:ce_metrics_all_models}, ordinal supervision generally outperforms binary supervision. In particular, soft supervision consistently improves ranking and continuous alignment metrics (AUC and Pearson correlation with the annotation mean) compared to Binary Soft. 
For the binary F1 metric, however, the effect of ordinal granularity depends on whether multi-annotator uncertainty is preserved. Under hard supervision, binary targets consistently outperform ordinal targets. Under soft supervision, by contrast, ordinal targets achieve higher binary F1 on five of the six datasets.
 
Given the clear benefits of preserving granularity under soft supervision
(\cref{fig:wikipedia_brier}), we focus primarily on how granularity affects model calibration.   To examine this granularity effect more closely, we construct intermediate 3-point and 5-point soft-target representations on the Wikipedia Talk dataset for analysis.
\footnote{
Starting from the original seven-point target
$\mathbf{q}_i=(q_{i0},\ldots,q_{i6})$, we merge adjacent categories while
preserving the midpoint and binary boundary:
$\mathbf{q}_i^{(3)}=(q_{i0}+q_{i1}+q_{i2},\,q_{i3},\,
q_{i4}+q_{i5}+q_{i6})$ and
$\mathbf{q}_i^{(5)}=(q_{i0}+q_{i1},\,q_{i2},\,q_{i3},\,q_{i4},\,
q_{i5}+q_{i6})$. Both mappings preserve the original positive-class mass
$q_i^+=\sum_{k=3}^{6}q_{ik}$.}  
As shown in \cref{tab:wikipedia_3pt_5pt_ordinal_soft_brier}, finer-grained soft supervision generally improves model calibration. Specifically, the full 7-point target achieves the lowest Brier score for six of the eight models, while the 5-point target performs best for BERT-Large and Qwen3.

\begin{figure*}[t]
    \centering
    \includegraphics[width=1\linewidth]{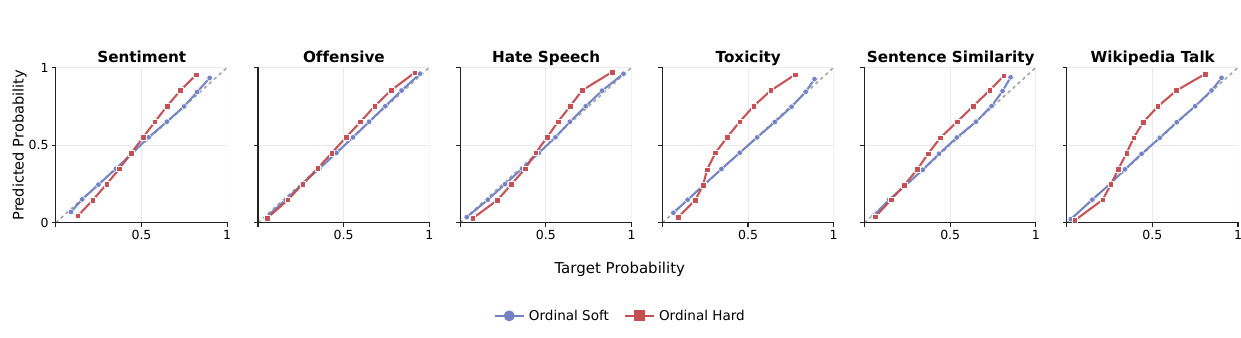}
    \caption{Reliability diagrams comparing predicted probabilities with empirical frequencies under Ordinal Soft and Ordinal Hard supervision.}
    \label{fig:reliability_diagram}
\end{figure*}

\begin{table}[!t]
\centering
\small
\renewcommand{\arraystretch}{1.11}
\begin{tabular}{lccll}
\toprule
\textbf{Models} & \textbf{Binary} & \textbf{3-point }& \textbf{5-point }& \textbf{7-point }\\
\midrule
MiniLM        & 0.0377 & 0.0369 & 0.0366 & \textbf{0.0364} \\
MPNet         & 0.0378 & 0.0366 & 0.0366 & \textbf{0.0365} \\
BERT Base     & 0.0322 & 0.0323 & 0.0320 & \textbf{0.0318} \\
BERT Large    & 0.0322 & 0.0310 & \textbf{0.0306} & 0.0309 \\
RoBERTa Base  & 0.0326 & 0.0308 & 0.0305 & \textbf{0.0303} \\
RoBERTa Large & 0.0297 & 0.0283 & 0.0282 & \textbf{0.0279} \\
Llama 3.1     & 0.0304 & 0.0291 & 0.0285 & \textbf{0.0284} \\
Qwen 3        & 0.0293 & 0.0274 & \textbf{0.0267} & 0.0270 \\
\bottomrule
\end{tabular}
\caption{Wikipedia Talk Brier scores ($\downarrow$) for models trained with Binary Soft (BS), 3-point Ordinal Soft, 5-point Ordinal Soft, and the full 7-point Ordinal Soft targets. For a fair comparison across target granularity, all predictions are evaluated on the unified binary task by mapping the probability mass of the ordinal classes on each side of the binary threshold.}
\label{tab:wikipedia_3pt_5pt_ordinal_soft_brier}
\end{table}

\subsection{Training Stability under Ordinal Supervision}
We further investigate which properties of the test instances might account for the performance difference between Binary Soft and Ordinal Soft supervision. We compare
predictive and calibration performance across several subsets of the test sets, including
instances whose target means lie near or far from the binary threshold; and
instances within relatively high or low annotation variance bins. However, these analyses do
not reveal a consistent pattern across datasets or model families.

A much clearer pattern emerges in run-to-run prediction stability and training consistency. Across repeated independent training runs, we quantify stability using (i) the prediction flip rate, defined as the proportion of test instances whose predicted binary labels change between runs; and (ii) the absolute change in Brier score, defined as:

\[
\Delta \mathrm{Brier}
=
\left|
\mathrm{Brier}_{\mathrm{run}\,1}
-
\mathrm{Brier}_{\mathrm{run}\,2}
\right|.
\]

\noindent As shown in \cref{tab:soft_stability_by_model_type}, models trained with Binary Soft targets exhibit substantially higher prediction-change rates than those trained with Ordinal Soft targets, particularly among instances whose positive target mass lies within 0.1 of the classification threshold. For decoder models, for example, the change rate decreases from $15.06\%$ under Binary Soft supervision
to $11.90\%$ under Ordinal Soft supervision. The improved stability under Ordinal Soft supervision may result from the additional structured constraints imposed by the full ordinal label space, which reduce run-to-run variation. 


\begin{table}[!t]
\setlength{\tabcolsep}{3.6pt}
\renewcommand{\arraystretch}{1.12}
\centering
\small
\begin{tabular}{llcccc}
\toprule
\multirow{2}{*}{\textbf{Model Type}}
& \multirow{2}{*}{\textbf{Region}}
& \multicolumn{2}{c}{\textbf{Change Rate} $\downarrow$}
& \multicolumn{2}{c}{\textbf{Brier} $\Delta$ $\downarrow$} \\
\cmidrule(lr){3-4}
\cmidrule(lr){5-6}
& & {BS} & {OS}
& {BS} & {OS} \\
\midrule
\multirow{2}{*}{Sent-Transformer}
& Near Mid & 13.75\% & 12.79\% & 0.027 & 0.024 \\
& All & 7.99\% & 7.30\% & 0.030 & 0.027 \\
\hdashline
\multirow{2}{*}{Encoder Models}
& Near Mid & 12.06\% & 10.38\% & 0.023 & 0.018 \\
& All & 6.92\% & 6.06\% & 0.026 & 0.022 \\
\hdashline
\multirow{2}{*}{Decoder Models}
& Near Mid & 15.06\% & 11.90\% & 0.026 & 0.021 \\
& All & 8.02\% & 6.43\% & 0.029 & 0.023 \\
\bottomrule
\end{tabular}
\caption{Stability comparison between Binary Soft and Ordinal Soft supervision. Change Rate denotes the proportion of test instances whose binary predictions differ across repeated runs, while Brier $\Delta$ denotes the mean absolute difference in Brier scores across two repeated runs. \textit{Near Mid} refers to instances whose target positive mass lies within 0.1 of the binary threshold. 
}
\label{tab:soft_stability_by_model_type}
\end{table}

\begin{figure*}[!t]
    \centering
    \includegraphics[width=1\linewidth]{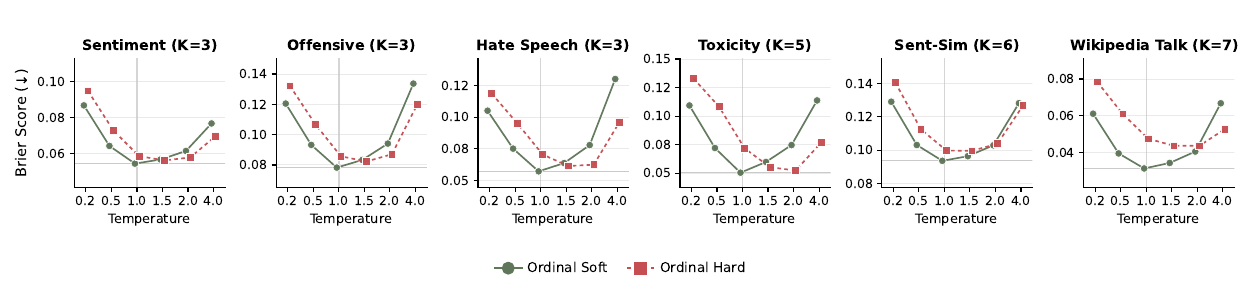}
\caption{Brier scores under temperature scaling for models trained with hard and soft targets. Temperature scaling adjusts the sharpness of the predicted probability distributions. A temperature of $T=1$ corresponds to no adjustment.}
\label{fig:temperature_scaling_roberta}
\end{figure*}

\subsection{Multi-Annotator Uncertainty Improves Model Calibration}
\label{sec:uncertainty-results}

The results in \cref{fig:wikipedia_brier} and \cref{tab:ce_metrics_all_models} show that annotation uncertainty is a key factor in model calibration. 
To examine this effect more closely, we focus on the ordinal label space and analyze the calibration differences between Ordinal Hard and Ordinal Soft supervision.\footnote{Different from \cref{tab:ce_metrics_all_models}, where Brier scores are computed after aggregating predictions to the binary task, this section directly evaluates how closely ordinal predicted probabilities match the corresponding empirical annotation probabilities.}

Reliability diagrams assess calibration across confidence levels by dividing predicted positive probabilities into equal-width bins and plotting the mean empirical positive probability against the mean predicted probability in each bin. Perfect calibration corresponds to the diagonal line ($y = x$). Deviations above or below this line indicate overestimation or underestimation of the empirical probabilities, respectively.
The reliability diagrams in \cref{fig:reliability_diagram} show that models trained with Ordinal Soft targets remain substantially closer to the ideal calibration line across all datasets. In contrast, Ordinal Hard supervision produces systematic miscalibration and sharpens the predicted distributions. Predicted probabilities tend to underestimate empirical probabilities in low-probability regions but overestimate them in medium- and high-probability regions.
This pattern indicates model predictions from hard labels are pushed away from intermediate values toward the extremes.

\subsection{Effect of Post-Hoc Temperature Scaling}


To diagnose the underlying cause of miscalibration, we investigate whether the errors induced by hard supervision stem from systematic distortion toward excessive predictive sharpness and whether post-hoc calibration can mitigate this effect. To test these hypotheses, we apply temperature scaling \cite{guo2017calibration} as a diagnostic tool. Temperature scaling provides a principled, single-parameter method to rescale predictive confidence (softening or sharpening the output distribution) without altering the relative ranking or predicted classes.

Given the logits $\mathbf{z} = (z_1, \dots, z_K)$ produced by a trained model, temperature scaling calibrates the predicted probabilities as:
\begin{equation}
\hat{p}_k = \frac{\exp(z_k / T)}{\sum_{j=1}^{K} \exp(z_j / T)},
\end{equation}

\noindent where $T > 1$ smooths predictive distributions by reducing confidence, while $0 < T < 1$ sharpens them.
If predicted distributions are systematically sharper than the empirical annotation distributions, increasing the temperature should improve alignment and calibration scores; conversely, lower temperatures can correct overly flat outputs.
We investigate calibration behavior under different temperatures (T $\in$ \{0.2, 0.5, 1.0, 1.5, 2.0, 4.0\}).
As shown in \cref{fig:temperature_scaling_roberta}, among the tested temperature values, models trained with soft targets achieve their best calibration at $T=1$, indicating that the uncertainty encoded in their original predictions is already well aligned with empirical annotation. In contrast, models trained with hard targets consistently benefit from temperatures greater than one, implying that their original predictions are systematically sharper than the observed distribution. 
The difference between hard and soft supervision is particularly evident on the Toxic and Wikipedia Talk datasets, where hard-supervised models require pronounced post-hoc smoothing ($T=2$) to achieve their best calibration. 
We also find that temperature scaling cannot fully compensate for the information lost when using hard labels.
Even after post-hoc calibration, hard-supervised models remain less calibrated than their soft-supervised counterparts. The gap is most pronounced for datasets with finer-grained label scales, such as sentence similarity with six categories and Wikipedia Talk with seven.
One possible explanation is that temperature scaling applies a single global adjustment to prediction sharpness, whereas uncertainty is inherently instance-dependent: some examples are clear, while others are genuinely ambiguous. A single global temperature therefore cannot restore the varying levels of uncertainty removed during aggregation. Its effectiveness also depends on estimating the exact temperature value from validation data, which may not transfer optimally to unseen test data in practice. Post-hoc calibration is thus an imperfect substitute for supervision that directly preserves annotation uncertainty. For tasks involving semantic uncertainty or human disagreement, collecting multiple judgments and representing targets as probability distributions remain essential.

\section{Conclusion}

This work investigates a common yet largely unquestioned aspect of model calibration: the uncertainty and ordinal granularity in supervision. Across six subjective NLP datasets and eight models, supervision with full ordinal distributions consistently improves calibration and alignment with empirical annotation probabilities. Aggregating multi-annotator Likert ratings into a single label discards information about human disagreement and semantic ambiguity, resulting in systematically miscalibrated predictions. Under soft supervision, reducing fine-grained Likert-scale annotations to coarser target representations also degrades calibration and run-to-run stability, particularly for instances near the decision boundary.
Reliability diagrams and temperature-scaling analyses further indicate that the observed miscalibration originates partly from the supervision signal itself. Models trained with hard labels produce systematically over-concentrated predictive distributions, while models trained on annotation distributions are often best calibrated without additional post-hoc adjustment.
Taken together, these findings show that calibration errors are not solely consequences of model architecture or optimization, but also arise from how supervision targets are constructed. For tasks involving semantic uncertainty or human disagreement, it is essential to collect fine-grained judgments from multiple annotators. Representing the targets as probability distributions during training offers a simple and effective way to improve calibration in subjective NLP tasks.

\section*{Acknowledgments}
Funded by the Deutsche Forschungsgemeinschaft (DFG, German Research Foundation) – SFB 1718 – 538184825



\bibliography{aaai2027}

@inproceedings{kumar2021designing,
  title={Designing toxic content classification for a diversity of perspectives},
  author={Kumar, Deepak and Kelley, Patrick Gage and Consolvo, Sunny and Mason, Joshua and Bursztein, Elie and Durumeric, Zakir and Thomas, Kurt and Bailey, Michael},
  booktitle={Seventeenth Symposium on Usable Privacy and Security (SOUPS 2021)},
  pages={299--318},
  year={2021}
}

@inproceedings{zhang2026modeling,
  title={Modeling human perspectives with socio-demographic representations},
  author={Zhang, Leixin and Coltekin, Cagri},
  booktitle={Findings of the Association for Computational Linguistics: ACL 2026},
  pages={40781--40794},
  year={2026}
}

@inproceedings{potts-etal-2021-dynasent,
    title = "{D}yna{S}ent: A Dynamic Benchmark for Sentiment Analysis",
    author = "Potts, Christopher  and
      Wu, Zhengxuan  and
      Geiger, Atticus  and
      Kiela, Douwe",
    editor = "Zong, Chengqing  and
      Xia, Fei  and
      Li, Wenjie  and
      Navigli, Roberto",
    booktitle = "Proceedings of the 59th Annual Meeting of the Association for Computational Linguistics and the 11th International Joint Conference on Natural Language Processing (Volume 1: Long Papers)",
    month = aug,
    year = "2021",
    address = "Online",
    publisher = "Association for Computational Linguistics",
    url = "https://aclanthology.org/2021.acl-long.186/",
    doi = "10.18653/v1/2021.acl-long.186",
    pages = "2388--2404"
}

@article{yang2025qwen3,
  title={Qwen3 technical report},
  author={Yang, An and Li, Anfeng and Yang, Baosong and Zhang, Beichen and Hui, Binyuan and Zheng, Bo and Yu, Bowen and Gao, Chang and Huang, Chengen and Lv, Chenxu and others},
  journal={arXiv preprint arXiv:2505.09388},
  year={2025}
}

@article{grattafiori2024llama,
  title={The llama 3 herd of models},
  author={Grattafiori, Aaron and Dubey, Abhimanyu and Jauhri, Abhinav and Pandey, Abhinav and Kadian, Abhishek and Al-Dahle, Ahmad and Letman, Aiesha and Mathur, Akhil and Schelten, Alan and Vaughan, Alex and others},
  journal={arXiv preprint arXiv:2407.21783},
  year={2024}
}

@inproceedings{devlin2019bert,
  title={Bert: Pre-training of deep bidirectional transformers for language understanding},
  author={Devlin, Jacob and Chang, Ming-Wei and Lee, Kenton and Toutanova, Kristina},
  booktitle={Proceedings of the 2019 conference of the North American chapter of the association for computational linguistics: human language technologies, volume 1 (long and short papers)},
  pages={4171--4186},
  year={2019}
}

@inproceedings{benito-santos-ghajari-2025-beyond,
    title = "Beyond Averages: Learning with Annotator Disagreement in {STS}",
    author = "Benito-Santos, Alejandro  and
      Ghajari, Adrian",
    editor = "Christodoulopoulos, Christos  and
      Chakraborty, Tanmoy  and
      Rose, Carolyn  and
      Peng, Violet",
    booktitle = "Proceedings of the 2025 Conference on Empirical Methods in Natural Language Processing",
    month = nov,
    year = "2025",
    address = "Suzhou, China",
    publisher = "Association for Computational Linguistics",
    url = "https://aclanthology.org/2025.emnlp-main.1800/",
    doi = "10.18653/v1/2025.emnlp-main.1800",
    pages = "35551--35557",
    ISBN = "979-8-89176-332-6"
}

@inproceedings{zhou2024batch,
  title={Batch calibration: Rethinking calibration for in-context learning and prompt engineering},
  author={Zhou, Han and Wan, Xingchen and Proleev, Lev and Mincu, Diana and Chen, Jilin and Heller, Katherine and Roy, Subhrajit},
  booktitle={International Conference on Learning Representations},
  volume={2024},
  pages={49--70},
  year={2024}
}

@article{minderer2021revisiting,
  title={Revisiting the calibration of modern neural networks},
  author={Minderer, Matthias and Djolonga, Josip and Romijnders, Rob and Hubis, Frances and Zhai, Xiaohua and Houlsby, Neil and Tran, Dustin and Lucic, Mario},
  journal={Advances in neural information processing systems},
  volume={34},
  pages={15682--15694},
  year={2021}
}

@article{ovadia2019can,
  title={Can you trust your model's uncertainty? evaluating predictive uncertainty under dataset shift},
  author={Ovadia, Yaniv and Fertig, Emily and Ren, Jie and Nado, Zachary and Sculley, David and Nowozin, Sebastian and Dillon, Joshua and Lakshminarayanan, Balaji and Snoek, Jasper},
  journal={Advances in neural information processing systems},
  volume={32},
  year={2019}
}

@inproceedings{li-etal-2025-towards,
    title = "Towards Harmonized Uncertainty Estimation for Large Language Models",
    author = "Li, Rui  and
      Long, Jing  and
      Qi, Muge  and
      Xia, Heming  and
      Sha, Lei  and
      Wang, Peiyi  and
      Sui, Zhifang",
    editor = "Che, Wanxiang  and
      Nabende, Joyce  and
      Shutova, Ekaterina  and
      Pilehvar, Mohammad Taher",
    booktitle = "Proceedings of the 63rd Annual Meeting of the Association for Computational Linguistics (Volume 1: Long Papers)",
    month = jul,
    year = "2025",
    address = "Vienna, Austria",
    publisher = "Association for Computational Linguistics",
    url = "https://aclanthology.org/2025.acl-long.1118/",
    doi = "10.18653/v1/2025.acl-long.1118",
    pages = "22938--22953",
    ISBN = "979-8-89176-251-0"
}

@article{mukhoti2020calibrating,
  title={Calibrating deep neural networks using focal loss},
  author={Mukhoti, Jishnu and Kulharia, Viveka and Sanyal, Amartya and Golodetz, Stuart and Torr, Philip and Dokania, Puneet},
  journal={Advances in neural information processing systems},
  volume={33},
  pages={15288--15299},
  year={2020}
}

@article{wang2023calibration,
  title={Calibration in deep learning: A survey of the state-of-the-art},
  author={Wang, Cheng},
  journal={arXiv preprint arXiv:2308.01222},
  year={2023}
}

@inproceedings{zhuang-etal-2021-robustly,
    title = "A Robustly Optimized {BERT} Pre-training Approach with Post-training",
    author = "Zhuang, Liu  and
      Wayne, Lin  and
      Ya, Shi  and
      Jun, Zhao",
    editor = "Li, Sheng  and
      Sun, Maosong  and
      Liu, Yang  and
      Wu, Hua  and
      Liu, Kang  and
      Che, Wanxiang  and
      He, Shizhu  and
      Rao, Gaoqi",
    booktitle = "Proceedings of the 20th Chinese National Conference on Computational Linguistics",
    month = aug,
    year = "2021",
    address = "Huhhot, China",
    publisher = "Chinese Information Processing Society of China",
    url = "https://aclanthology.org/2021.ccl-1.108/",
    pages = "1218--1227",
    language = "eng"
}

@misc{wulczyn2016wikipedia,
  author       = {Wulczyn, Ellery and Thain, Nithum and Dixon, Lucas},
  title        = {Wikipedia Detox},
  year         = {2016},
  publisher    = {figshare},
  doi          = {10.6084/m9.figshare.4054689},
  url          = {https://doi.org/10.6084/m9.figshare.4054689}
}

@inproceedings{zhang2026disagreement,
  title={Quantifying and Predicting Disagreement in Graded Human Ratings
},
  author={Zhang, Leixin 
    and {\c{C}}{\"o}ltekin, {\c{C}}a{\u{g}}r{\i}},
  booktitle={Proceedings of the Fifth Workshop on Perspectivist Approaches to NLP (NLPerspectives) at Language Resources and Evaluation Conference (LREC) 2026},
  year={2026},
    publisher = "ELRA",
}

@inproceedings{baan-etal-2022-stop,
    title = "Stop Measuring Calibration When Humans Disagree",
    author = "Baan, Joris  and
      Aziz, Wilker  and
      Plank, Barbara  and
      Fernandez, Raquel",
    editor = "Goldberg, Yoav  and
      Kozareva, Zornitsa  and
      Zhang, Yue",
    booktitle = "Proceedings of the 2022 Conference on Empirical Methods in Natural Language Processing",
    month = dec,
    year = "2022",
    address = "Abu Dhabi, United Arab Emirates",
    publisher = "Association for Computational Linguistics",
    url = "https://aclanthology.org/2022.emnlp-main.124/",
    doi = "10.18653/v1/2022.emnlp-main.124",
    pages = "1892--1915"
}

@article{kennedy2020constructing,
  title={Constructing interval variables via faceted rasch measurement and multitask deep learning: a hate speech application},
  author={Kennedy, Chris J and Bacon, Geoff and Sahn, Alexander and von Vacano, Claudia},
  journal={arXiv preprint arXiv:2009.10277},
  year={2020}
}

@article{rosch1973natural,
  title={Natural categories},
  author={Rosch, Eleanor H},
  journal={Cognitive psychology},
  volume={4},
  number={3},
  pages={328--350},
  year={1973},
  publisher={Elsevier}
}

@incollection{rosch1973internal,
  title={On the internal structure of perceptual and semantic categories},
  author={Rosch, Eleanor H},
  booktitle={Cognitive development and acquisition of language},
  pages={111--144},
  year={1973},
  publisher={Elsevier}
}

@inproceedings{zhang2025proposal,
  title={Proposal: From One-Fit-All to Perspective Aware Modeling},
  author={Zhang, Leixin},
  booktitle={Proceedings of the 63rd Annual Meeting of the Association for Computational Linguistics (Volume 4: Student Research Workshop)},
  pages={1016--1025},
  year={2025}
}

@article{wiebe2005annotating,
  title={Annotating expressions of opinions and emotions in language},
  author={Wiebe, Janyce and Wilson, Theresa and Cardie, Claire},
  journal={Language resources and evaluation},
  volume={39},
  number={2},
  pages={165--210},
  year={2005},
  publisher={Springer}
}

@inproceedings{sang2022origin,
  title={The origin and value of disagreement among data labelers: A case study of individual differences in hate speech annotation},
  author={Sang, Yisi and Stanton, Jeffrey},
  booktitle={International Conference on Information},
  pages={425--444},
  year={2022},
  organization={Springer}
}

@inproceedings{frank2001simple,
  title={A simple approach to ordinal classification},
  author={Frank, Eibe and Hall, Mark},
  booktitle={European conference on machine learning},
  pages={145--156},
  year={2001},
  organization={Springer}
}

@inproceedings{ovesdotter-alm-2011-subjective,
    title = "Subjective Natural Language Problems: Motivations, Applications, Characterizations, and Implications",
    author = "Ovesdotter Alm, Cecilia",
    editor = "Lin, Dekang  and
      Matsumoto, Yuji  and
      Mihalcea, Rada",
    booktitle = "Proceedings of the 49th Annual Meeting of the Association for Computational Linguistics: Human Language Technologies",
    month = jun,
    year = "2011",
    address = "Portland, Oregon, USA",
    publisher = "Association for Computational Linguistics",
    url = "https://aclanthology.org/P11-2019",
    pages = "107--112",
}

@article{jiang-marneffe-2022-investigating,
    title = "Investigating Reasons for Disagreement in Natural Language Inference",
    author = "Jiang, Nan-Jiang  and
      de Marneffe, Marie-Catherine",
    journal = "Transactions of the Association for Computational Linguistics",
    volume = "10",
    year = "2022",
    publisher = "MIT Press",
    url = "https://aclanthology.org/2022.tacl-1.78",
    pages = "1357--1374",
    }

@inproceedings{huang2023culturally,
  title={Culturally aware natural language inference},
  author={Huang, Jing and Yang, Diyi},
  booktitle={Findings of the Association for Computational Linguistics: EMNLP 2023},
  pages={7591--7609},
  year={2023}
}

@inproceedings{plank-2022-problem,
    title = "The {``}Problem{''} of Human Label Variation: On Ground Truth in Data, Modeling and Evaluation",
    author = "Plank, Barbara",
    editor = "Goldberg, Yoav  and
      Kozareva, Zornitsa  and
      Zhang, Yue",
    booktitle = "Proceedings of the 2022 Conference on Empirical Methods in Natural Language Processing",
    month = dec,
    year = "2022",
    address = "Abu Dhabi, United Arab Emirates",
    publisher = "Association for Computational Linguistics",
    url = "https://aclanthology.org/2022.emnlp-main.731",
    doi = "10.18653/v1/2022.emnlp-main.731",
    pages = "10671--10682",
}

@article{kullback1951information,
  title={On information and sufficiency},
  author={Kullback, Solomon and Leibler, Richard A},
  journal={The annals of mathematical statistics},
  volume={22},
  number={1},
  pages={79--86},
  year={1951},
  publisher={JSTOR}
}

@article{platt1999probabilistic,
  title={Probabilistic outputs for support vector machines and comparisons to regularized likelihood methods},
  author={Platt, John and others},
  journal={Advances in large margin classifiers},
  volume={10},
  number={3},
  pages={61--74},
  year={1999},
  publisher={Cambridge, MA}
}

@inproceedings{zadrozny2002transforming,
  title={Transforming classifier scores into accurate multiclass probability estimates},
  author={Zadrozny, Bianca and Elkan, Charles},
  booktitle={Proceedings of the eighth ACM SIGKDD international conference on Knowledge discovery and data mining},
  pages={694--699},
  year={2002}
}

@inproceedings{guo2017calibration,
  title={On calibration of modern neural networks},
  author={Guo, Chuan and Pleiss, Geoff and Sun, Yu and Weinberger, Kilian Q},
  booktitle={International conference on machine learning},
  pages={1321--1330},
  year={2017},
  organization={PMLR}
}

@article{balanya2024adaptive,
  title={Adaptive temperature scaling for robust calibration of deep neural networks},
  author={Balanya, Sergio A and Maronas, Juan and Ramos, Daniel},
  journal={Neural Computing and Applications},
  volume={36},
  number={14},
  pages={8073--8095},
  year={2024},
  publisher={Springer}
}

@article{uma2022scaling,
  title={Scaling and disagreements: Bias, noise, and ambiguity},
  author={Uma, Alexandra and Almanea, Dina and Poesio, Massimo},
  journal={Frontiers in Artificial Intelligence},
  volume={5},
  pages={818451},
  year={2022},
  publisher={Frontiers Media SA}
}

@inproceedings{sap-etal-2020-social,
    title = "Social Bias Frames: Reasoning about Social and Power Implications of Language",
    author = "Sap, Maarten  and
      Gabriel, Saadia  and
      Qin, Lianhui  and
      Jurafsky, Dan  and
      Smith, Noah A.  and
      Choi, Yejin",
    editor = "Jurafsky, Dan  and
      Chai, Joyce  and
      Schluter, Natalie  and
      Tetreault, Joel",
    booktitle = "Proceedings of the 58th Annual Meeting of the Association for Computational Linguistics",
    month = jul,
    year = "2020",
    address = "Online",
    publisher = "Association for Computational Linguistics",
    url = "https://aclanthology.org/2020.acl-main.486/",
    doi = "10.18653/v1/2020.acl-main.486",
    pages = "5477--5490"
}

@inproceedings{reimers-2019-sentence-bert,
  title = "Sentence-BERT: Sentence Embeddings using Siamese BERT-Networks",
  author = "Reimers, Nils and Gurevych, Iryna",
  booktitle = "Proceedings of the 2019 Conference on Empirical Methods in Natural Language Processing",
  month = "11",
  year = "2019",
  publisher = "Association for Computational Linguistics",
  url = "https://arxiv.org/abs/1908.10084",
}



\end{document}